\documentclass[letterpaper]{article} 
\usepackage{aaai2027}  
\usepackage[hyphens]{url}  
\usepackage{graphicx} 
\usepackage{natbib}  
\usepackage{caption} 
\usepackage{algorithm}
\usepackage{algorithmic}
\usepackage{amsmath}
\usepackage{amsthm}
\usepackage{amssymb}
\usepackage{multirow}
\usepackage{booktabs}
\usepackage[table]{xcolor}

\newtheorem{definition}{Definition}
\newtheorem{assumption}{Assumption}
\newtheorem{lemma}{Lemma}

\newtheorem{proposition}{Proposition}
\definecolor{RHSpecBlue}{RGB}{235,244,255}
\newtheorem{remark}{Remark}

\definecolor{HyGenYellow}{RGB}{255,248,210}
\definecolor{SpareGreen}{RGB}{232,245,233}
\definecolor{RH-SpecPromptBlue}{RGB}{235,244,255}
\definecolor{RH-SpecPromptBorder}{RGB}{70,120,190}

\title{Keep Feeding: Accelerating AI Agents
via Rolling-Horizon Action Speculation}

\author{
    Ziyu Cheng\equalcontrib,
    Chang Han\equalcontrib,
    Songtao Guo\corresponding,
    Mingyan Li\corresponding,
    Wenhan Yu,
    Ying Zhou
}
\affiliations{
    The Key Laboratory of Dependable Service Computing in Cyber-Physical-Society (Ministry of Education)\\
    College of Computer Science, Chongqing University\\
    Research Center for Intelligent Computing, Chongqing University\\
    Chongqing, China, 400044\\
}

\begin{document}

\maketitle
\begingroup
\renewcommand\thefootnote{}%
\footnotetext{This paper has been accepted to the Main Technical Track of the 41st AAAI Conference on Artificial Intelligence (AAAI-27).}%
\endgroup

\begin{abstract}
Large language model (LLM)-based agents typically solve tasks through sequential decision processes, repeatedly observing context and reasoning about the next action. Speculative planning (SP) accelerates this process by drafting and executing multiple actions in parallel, but the SP and dynamic SP baselines remain round-based, starting the next iteration only after the current action batch has been verified.
Although dynamic-horizon SP methods trade off short-horizon action starvation against long-horizon mismatch-induced waste, they still decide \textit{how many actions to draft} per round rather than \textit{when to generate new candidates}, leaving cross-round parallelism underexploited.
In this paper, we introduce \textbf{\textsc{RH-Spec}}, a \textbf{R}olling-\textbf{H}orizon action \textbf{Spec}ulation scheduler that replaces isolated speculation rounds with a temporal rolling window and spatial branch-list rescue to enhance draft--verify overlap. The rolling window lets a faster draft model advance through consecutive candidates while adapting the window size based on recent verifier feedback.
Moreover, to enable quick recovery after draft--verify mismatches, \textsc{RH-Spec} prepares multiple alternative speculative branches at each lookahead position in the rolling window, with the branch budget controlled by a cost-aware multi-armed bandit.
Our empirical evaluations demonstrate that \textsc{RH-Spec} achieves the lowest average normalized latency across four agent setting-model combinations, reducing latency over \textsc{Sp}$(k=2)$ by 32.5\%, 16.5\%, 34.0\%, and 19.5\%, respectively. Ablations show that rolling refill reduces latency by 1.2\%--7.5\% for fixed-horizon \textsc{Sp} and by 8.3\%--25.4\% for \textsc{RH-Spec} with branch-list rescue, relative to their respective round-based variants.
\end{abstract}

\section{Introduction}
\begin{figure}[t]
\centering
\includegraphics[width=1\columnwidth]{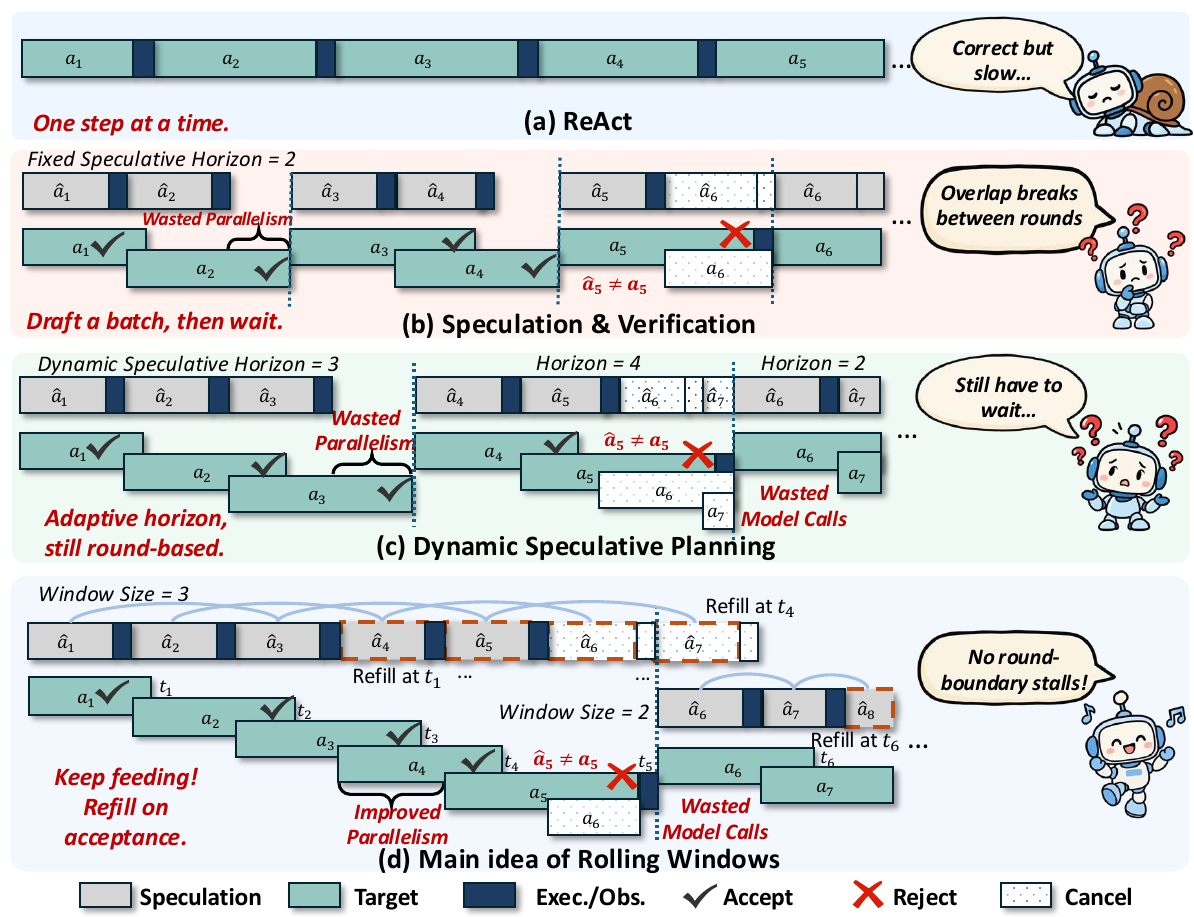}
\caption{Serial ReAct executes actions sequentially, while round-based
speculation prepares a new batch only after the current round is
resolved. \textsc{RH-Spec} advances and refills a rolling speculation
window as actions are accepted.}
\label{fig:react_sp}
\end{figure}

Large language model (LLM)-based tool-using agents have emerged as a general paradigm for complex automated
tasks across domains such as web navigation, software engineering, and embodied interaction~\citep{yao2023react}.
Rather than producing one-shot responses, agents typically follow reasoning frameworks such as ReAct, as shown in Figure~\ref{fig:react_sp}(a). They iteratively observe context, plan actions to invoke tools, and then incorporate tool results into subsequent reasoning~\citep{wang2023voyager,shinn2023reflexion,schick2023toolformer,karpas2022mrkl,shen2023hugginggpt,du2023improving}. Despite their strong performance, such agents often incur substantial planning latency~\citep{wu2023autogen}.

\paragraph{Speculative decoding and planning.}While many planning steps require only lightweight reasoning, uniformly using complex agent architectures is often inefficient.
Speculative execution hides latency by executing predicted actions before they are confirmed to be needed and rolling back incorrect speculation~\citep{kocher2020spectre,xiao2020speechminer}.
Speculative decoding (SD) brings this draft-and-verify idea to LLM inference: a lightweight and faster draft model proposes future tokens, and a
more capable but slower target model verifies them in parallel~\citep{stern2018blockwise,leviathan2023fast,chen2023accelerating,xia2023speculative,miao2024specinfer,cai2024medusa}.
Verified tokens are committed to the trajectory, while rejected ones are regenerated, showing that speculation can reduce decoding latency while preserving the lossless generation distribution.

Recent work has adapted draft-and-verify acceleration to agents by extending SD from tokens to actions. As shown in Figure~\ref{fig:react_sp}(b), an approximation agent drafts future behavior and a target agent validates it before commitment~\citep{hua2024interactive}. Then, DualSpec~\citep{zhong2026dualspec} accelerates deep-research agents by exploiting action heterogeneity, applying different speculation strategies to Search and Visit actions with a lightweight semantic verifier.
To balance the latency gains of longer speculation horizons against the additional cost of mismatch-induced wasted speculation, DSP~\citep{guan2025dynamic}, as shown in Figure~\ref{fig:react_sp}(c), dynamically adjusts the speculation horizon of each round.

Although these methods improve speculative planning by refining candidate generation and verification rules, \textit{SP} and \textit{DSP} still fundamentally follow a round-based execution framework. In each round, a fixed- or dynamic-length batch of speculative actions is drafted first, and no new candidates are replenished until the current speculative actions are either fully verified or invalidated.
This framework creates a tradeoff in terms of rounds' horizon (i.e., the number of action steps). That is a short horizon can exhaust prepared candidates after consecutive accepts and create a refill gap before the next round is ready, whereas a long horizon causes more downstream speculative work to be discarded after an early mismatch.

\paragraph{Insight.}
In Figure~\ref{fig:react_sp}~(b) and~(c), parallelism is wasted
when acceptance spans a round boundary.
Although consecutive accepted actions lie on the same valid
speculative trajectory, round-based execution defers the candidates
in the next round until the current round is verified.
This reveals a scheduling bottleneck in candidate generation
across round boundaries, even when the speculation horizon is
dynamically adjusted.
Based on this insight, our main idea is to replace separate
speculation rounds with a rolling speculation window.
As shown in Figure~\ref{fig:react_sp}(d), the window advances
and feeds consecutive speculative actions, keeping action candidates available
ahead of the verifier and thereby improving parallelism.

\paragraph{Challenge.}Because action candidates are continuously fed, rolling speculation further complicates the latency-cost trade-off, making timely horizon adjustment critical despite delayed verifier feedback.
That is, the drafter must maintain sufficient lookahead to keep feeding the verifier, but excessive lookahead increases draft cost and exposes more dependent speculative work to invalidation after a mismatch.
Therefore, \textit{the central challenge is to adapt the lookahead distance under uncertain, time-varying verification outcomes}.

To address this issue, we introduce \textbf{RH-Spec}, a \textbf{R}olling-\textbf{H}orizon action \textbf{Spec}ulation scheduler for lossless agent acceleration. To enable adaptive lookahead horizon and cost-aware mismatch recovery, \textsc{RH-Spec} controls the rolling horizon through two improved temporal-spatial mechanisms:
\begin{itemize}
\item \textbf{Temporal rolling-horizon action speculation}. We propose a verification-coupled rolling window that advances with speculative actions and continuously replenishes these candidates for verification, eliminating round-boundary stalls in candidate generation.
Based on this, an acceptance-driven controller adapts the lookahead from verifier feedback, enhancing draft-verify overlap while limiting wasted speculation.

\item \textbf{Spatial branch-list rescue.}
\textsc{RH-Spec} preserves alternative branches at each lookahead position so that, when the primary draft mismatches the target, a valid branch can be immediately promoted instead of discarding the entire speculative path. Moreover, a cost-aware bandit selects the branch budget for each lookahead position using the observed rescue rate, a budget-dependent cost penalty, and an exploration bonus for budgets with fewer observations.
\end{itemize}
The overview of \textsc{RH-Spec} is presented in Figure~\ref{fig:kvf-idea}.
Our evaluation shows that \textsc{RH-Spec} consistently reduces average normalized latency, improving over \textsc{Sp}$(k=2)$ by 32.5\%, 16.5\%, 34.0\%, and 19.5\% across the four setting--model combinations.

\section{Related Work}
\paragraph{LLM-based agents.}
LLM-based agents commonly operate through a sequential process of
reasoning, acting, and observing, in which each action depends on
prior interactions~\citep{yao2023react}. This dependency is inherent
to agents that interact with external tools and environments. Each
interaction updates the agent's state, and the agent cannot determine
its next action until the corresponding observation becomes
available~\citep{schick2023toolformer,nakano2021webgpt}. More complex
reasoning methods, such as iterative refinement and multi-agent
deliberation, may require additional model calls and further lengthen
this process~\citep{madaan2023selfrefine,du2023improving,
wu2023autogen}. As a result, agent latency depends on both individual
model-call costs and sequential action execution and observation
processing. This limitation motivates the speculative execution of
actions likely to be required in subsequent steps.

\paragraph{Speculative decoding.}
Speculative execution reduces latency in computer architecture by
executing predicted instructions before confirmation and discarding
incorrect results~\citep{kocher2020spectre}.
Speculative decoding applies this principle to autoregressive
generation.
A lightweight draft model proposes tokens, and a stronger target
model verifies them in parallel
~\citep{stern2018blockwise,leviathan2023fast,chen2023accelerating}.
Accepted tokens are committed. At the first rejection, the decoder discards
the remaining draft tokens and samples a replacement token
from the adjusted distribution.
Subsequent work improves decoding efficiency through specialized
draft models~\citep{xia2023speculative},
tree-based verification~\citep{miao2024specinfer},
multiple decoding heads~\citep{cai2024medusa},
and throughput-oriented draft-tree optimization~\citep{han2027howfar}.
These studies establish the principle of lossless speculation:
candidate generation may be approximate, but commitment is
determined by target model.

\paragraph{Speculative agent planning and execution.}
Recent work extends speculation from tokens to agent planning,
action execution, and tool use.
Interactive Speculative Planning uses an approximation agent to
draft planning steps while a target agent verifies them
asynchronously~\citep{hua2024interactive}.
Dynamic Speculative Agent Planning uses an online
predictor to estimate the speculation horizon from
the current partial trajectory~\citep{guan2025dynamic}.
Speculative Actions uses faster models to predict future actions,
executes branches in parallel, and commits those matching the
actor's subsequent decisions~\citep{ye2025speculativeactions}.
SpecHop maintains speculative threads for multi-hop retrieval and verifies predicted observations when target tool results become available~\citep{saberi2026spechop}.
B-PASTE~\citep{song2026bpaste} uses control and data flow patterns to prepare bounded branches of future tool invocations.
Other systems speculate tool calls during inference: Speculative
Tool Calls overlaps predicted tool execution with model generation, while SPORK forks ongoing generation to predict and dispatch an upcoming tool call~\citep{nichols2025speculativetools,bai2026spork}.

\section{Methodology}
\subsection{Preliminary}
Speculative planning introduces two roles into the agent environment loop: a drafter $\mathcal{D}$ and a verifier $\mathcal{V}$.

\begin{definition}[Speculative \& verified actions]
An action is an executable operation selected by an agent, such as invoking a tool or generating the final response to the user.
A speculative action, denoted $\hat{a}_t$,
is a candidate action proposed for the agent's execution step $t$ by $\mathcal{D}$.
A verified action, denoted $a_t$, is the action confirmed by $\mathcal{V}$ and
committed to the trajectory.
\end{definition}

\begin{definition}[Observation]
An observation is the environment feedback returned after action execution. Let $\hat{o}_t$ be the observation related to the drafted action $\hat{a}_t$.
As the drafter $\mathcal{D}$ generates a batch of $w_t$ eligible drafted actions $\{\hat{a}_{t+i}\}_{i=0}^{w_t-1}$, these actions are executed on isolated environment snapshots along the draft path, yielding the corresponding observation sequence $\{\hat{o}_{t+i}\}_{i=0}^{w_t-1}$.
During the verification process, if a reusable primary or rescue entry matches the verifier-selected action and the committed parent state and context, \textsc{RH-Spec} adopts its successor state and observation. Otherwise, it executes the selected action once from the committed state.
\end{definition}

\begin{definition}[Context]
The context $c_t$ at agent step $t$ consists of the initial agent prompt, including the task instruction and tool specification, followed by the committed action-observation history from steps $1,\ldots,t-1$. That is,
the context $c_t$ is updated by successively appending the committed transition:
\begin{equation}
\displaystyle c_t=c_{t-1}\oplus(a_{t-1},o_{t-1}),\qquad t\ge 2,
\label{eq:context_update}
\end{equation}
where $\oplus$ appends an action--observation pair to the previous context.
At each step $t$, the drafter predicts a speculative action through the distribution $\hat{a}_t \sim\mathcal{D}(\cdot\mid c_{t})$
conditioned on the current context $c_{t}$.
\end{definition}

\begin{definition}[Trajectory]
A trajectory is a sequence of contexts, actions, and observations. Over $n$ execution steps, the draft and verifier trajectories are $\hat{\tau}=\{(c_t,\hat{a}_t,\hat{o}_t)\}_{t=1}^{n}$
and
$\tau=\{(c_t,a_t,o_t)\}_{t=1}^{n}$, respectively.
\end{definition}

\paragraph{Objective.}
At each step $t$, \textsc{RH-Spec} observes the current context $c_t$ and outputs a scheduling decision $\phi_t$ to control the rolling speculation window:
\begin{equation}
\phi_t\sim\pi(\cdot\mid c_t),
\label{eq:phi_t}
\end{equation}
where $\pi$ denotes the speculative scheduling policy.
The decision $\phi_t$ determines how many candidate actions are
maintained ahead of the verifier to ensure a continuous supply
for verification. While this design improves overlap between
drafting and verification, a mismatch may invalidate prepared
candidates and incur recovery overhead.
To mitigate the overhead, the scheduling policy $\pi$ dynamically controls the speculative preparation process under a lossless commitment constraint:
\begin{equation}
\begin{aligned}
\min_{\pi}\quad & \mathbb{E}[L(\pi)+\lambda C(\pi)]\\
\mathrm{s.t.}\quad & \tau_{\pi}\mathrel{\overset{d}{=}}\tau,
\end{aligned}
\label{eq:objective}
\end{equation}
where $\tau_{\pi}$ denotes the committed trajectory produced under scheduling policy $\pi$.
The constraint $\displaystyle \tau_{\pi}\overset{d}{=}\tau$ requires the scheduling policy to preserve the distribution of committed trajectories produced by serial execution with the same verifier.
Here, $L(\pi)$ and $C(\pi)$ denote the end-to-end latency and speculative action-generation token cost, respectively, with $\lambda$ controlling their trade-off.

\subsection{Overview of \textsc{RH-Spec}}
(1) To increase latency gains, \textsc{RH-Spec} separates action-candidate feeding into temporal and spatial dimensions, implemented by the rolling window and branch-list rescue, respectively. Temporal consecutive candidates advance the rolling window once accepted.
Spatial rescue candidates are maintained in off-window alternative branches.
Upon a mismatch, \textsc{RH-Spec} switches to the branch whose candidate matches the verified action, making it the new primary draft path.
(2) To reduce the token cost, an online controller is proposed in \textsc{RH-Spec} to instantiate the stepwise scheduling decision as $\phi_t=(w_t,\mathbf{b}_t)$. The temporal budget $w_t$ determines how many continuation candidates are maintained within the rolling window, while the spatial budget $\mathbf{b}_t=(b_{t+i})_{i=0}^{w_t-1}$ bounds the number of rescue branches.

Before detailing \textsc{RH-Spec}, we further define the draft candidates along these two dimensions.

\begin{definition}[Primary \& Rescue candidates]
With scheduling decision $\phi_t=(w_t,\mathbf{b}_t)$,
\textsc{RH-Spec} constructs one primary candidate and a list of rescue
branches for each lookahead position $t+i, \forall i=0,\ldots,w_t-1$, $\mathcal{A}_{t+i}
=
\left(
\hat{a}_{t+i},
\mathcal{B}_{t+i}
\right), $
where $\mathcal{B}_{t+i}
=
\left\{
\mathcal{B}_{t+i}^{(j)}
\right\}_{j=1}^{|\mathcal B_{t+i}|}$ is the rescue-branch list available for reuse ($\displaystyle |\mathcal B_{t+i}|\le b_{t+i}$).
The $j$-th rescue branch at position $t+i$ is defined as
\begin{equation}
\mathcal{B}_{t+i}^{(j)}
=
\left(
\tilde{a}_{t+i}^{(j)},
\tilde{a}_{t+i+1}^{(j)\prime}
\right),
\qquad
j=1,\ldots,|\mathcal B_{t+i}|,
\end{equation}
containing the rescue candidate at the targeted position together with an additional one-step speculative continuation.
\end{definition}

\begin{figure*}[t]
\centering
\includegraphics[width=0.99\textwidth]{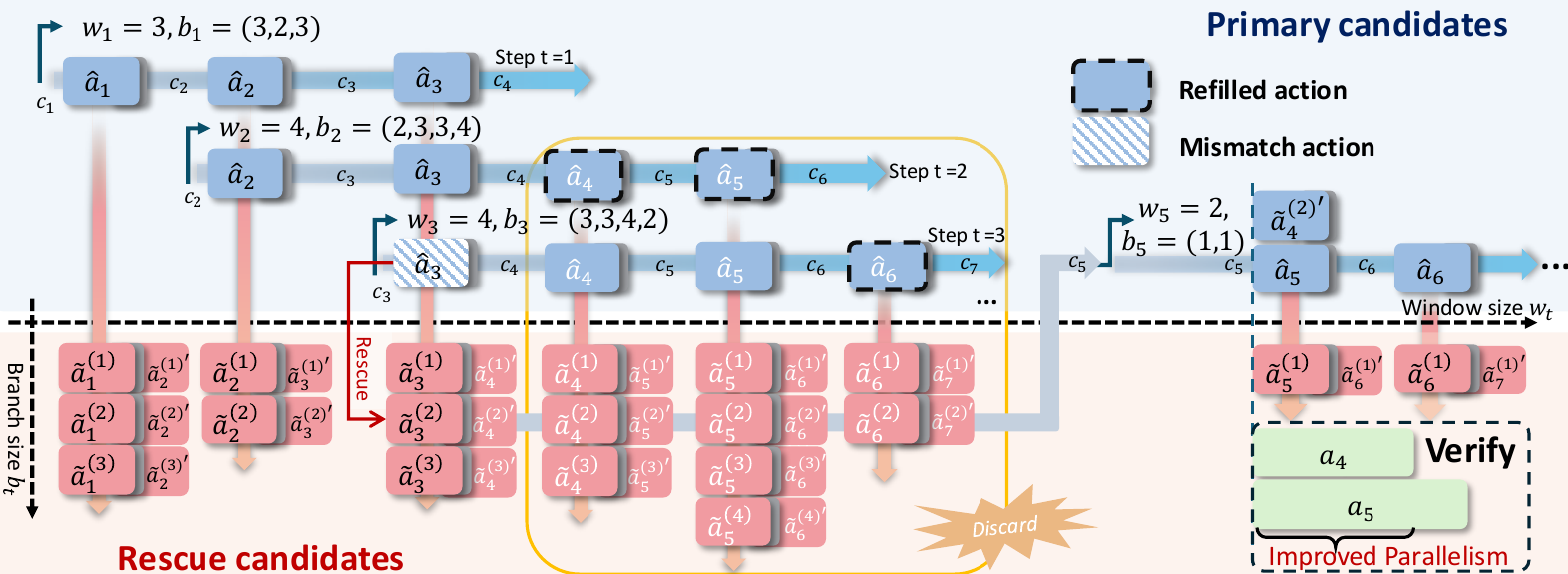}
\caption{Workflow of \textsc{RH-Spec} with a rolling speculation
window and branch-list rescue. Each lookahead position contains
one primary candidate and multiple rescue branches with one-step
continuations. Accepted primary candidates advance and refill the
window. After a primary path mismatch, a matching rescue branch
becomes the new primary path.}
\label{fig:kvf-idea}
\end{figure*}

\paragraph{Branch-list rescue.}
Figure~\ref{fig:kvf-idea} illustrates the runtime workflow of \textsc{RH-Spec} with branch-list rescue:

\textbf{Case 1: Primary match.}
If $\hat{a}_t=a_t$ and the primary entry is reusable, the primary candidate is accepted.
\textsc{RH-Spec} obtains the next scheduling decision
$\phi_{t+1}=(w_{t+1},\mathbf{b}_{t+1})$.
The remaining candidates
$\{\hat{a}_{t+i}\}_{i=1}^{w_t-1}$ along the primary path are
retained up to the new window size, and
$\max\{0,w_{t+1}-w_t+1\}$ new primary candidates are appended.

\textbf{Case 2: Rescue match.}
If $\hat{a}_t\neq a_t$ but at least one rescue candidate
matches the verified action, let
\begin{equation}
j^\star
=
\min
\left\{
j\in\{1,\ldots,|\mathcal B_t|\}
\mid
\tilde{a}_t^{(j)}=a_t
\right\}.
\end{equation}
\textsc{RH-Spec} then selects the rescue branch
$\mathcal{B}_t^{(j^\star)}$ and switches the primary path.
It reuses the branch's cached successor state and real observation and promotes the
associated one-step continuation $\tilde{a}_{t+1}^{(j^\star)\prime}$
(generated from that real observation and pre-executed on an isolated
snapshot when eligible) to the next primary position for verification at step $t+1$,
allowing the rescued path to continue without a refill delay.
Then, \textsc{RH-Spec} discards all other candidate structures,
while retaining the selected rescue candidate and its one-step
continuation.

\textbf{Case 3: No match.}
If no reusable primary or rescue entry matches the
verified action, \textsc{RH-Spec} enters recovery, commits the verified
action $a_t$, updates the context, and discards all candidate
structures.

\paragraph{Losslessness of \textsc{RH-Spec}.}
From the above cases, \textsc{RH-Spec} modifies only candidate preparation. \textsc{RH-Spec} commits the action selected by the verifier for the current context. On a cache hit, it adopts the successor state and observation obtained by executing that action from the same parent state. Under Assumption~1 and the verifier sampling condition, \textsc{RH-Spec} and serial execution induce the same distribution over committed trajectories (Proposition~1 in the Appendix).

\subsection{Online Scheduling Controller}
\label{sec:online-controller}
\textsc{RH-Spec} regulates draft candidates along both temporal and spatial dimensions: the rolling window sustains draft--verify overlap when the primary path remains reliable, while rescue lists reduce recovery stalls after rejection. Accordingly, \textsc{RH-Spec} adapts these budgets online based on verifier feedback. Algorithm~\ref{alg:kvf} summarizes this online process.

\paragraph{Window-budget control.}
\textsc{RH-Spec} adapts the window size according to recent primary path
acceptance outcomes.
Formally, \textsc{RH-Spec} maintains an exponentially weighted moving average (EWMA) $m_t\in[0,1]$ that summarizes the acceptance feedback observed through outcome history:
\begin{equation}
\begin{aligned}
m_t
={}&
\alpha y_{t-1}
+\alpha(1-\alpha)y_{t-2}
+\cdots \\
&+
\alpha(1-\alpha)^{t-2}y_1
+
(1-\alpha)^{t-1}m_1,
\end{aligned}
\label{eq:window-ewma}
\end{equation}
where $m_1\in[0,1]$ is the initial value, and
\begin{equation}
y_{t-1}=\mathbb{I}[\hat{a}_{t-1}=a_{t-1}] \in\{0,1\},
\label{eq:y_t}
\end{equation}
denotes the outcome feedback observed after verification at step $t-1$. The parameter $\alpha\in(0,1]$ controls the responsiveness to recent feedback.

At the beginning of step $t$, \textsc{RH-Spec} selects the window size based on $m_t$ as
\begin{equation}
w_t=\phi_W(m_t),
\qquad
w_t\in\mathcal{W},
\label{eq:window-control}
\end{equation}
where $\mathcal{W}$ is the set of admissible window sizes and
$\phi_W(\cdot)$ is a non-decreasing mapping.
A larger $m_t$ signals a more reliable primary path and thus permits a wider speculation window, whereas a smaller $m_t$ reflects frequent mismatches and favors a narrower window to limit invalidated downstream speculation.
This monotone response is formalized by Lemma~1 in the appendix: under the non-decreasing window mapping $\phi_W$ in Eq.~\eqref{eq:window-control}, consecutive matches cannot reduce the selected window size, whereas consecutive mismatches cannot enlarge it.

\paragraph{Branch-budget control.}
Branch-size selection trades rescue coverage for generation overhead. Larger branch lists expose more alternative actions and may improve recovery from primary path mismatches, but they also consume additional draft tokens even when no rescue is needed.

To reduce the overhead brought by branch-rescue, \textsc{RH-Spec} formulates branch-size selection as a cost-aware multi-armed bandit problem. Each admissible branch size $b\in\mathcal{S}_B$ defines an arm. When preparing a new lookahead position $t+i$, the controller selects an arm $b_{t+i}$ and requests up to $b_{t+i}$ rescue candidates as well as their associated one-step continuations for that position.
The prompt template and benchmark-specific action schemas used for
rescue candidate generation are provided in
Appendix.

Similarly, for the selected arm $b_t$, the rescue outcome feedback is defined as
\begin{equation}
\rho_t
=
\mathbb{I}\!\left[
\hat a_t\neq a_t
\;\land\;
\exists j\in\{1,\ldots,|\mathcal B_t|\}:
\tilde a_t^{(j)}=a_t
\right].
\label{eq:rescue-outcome}
\end{equation}
Thus, $\rho_t=1$ if the primary candidate mismatches the verified action and the selected rescue list contains a matching alternative; otherwise, $\rho_t=0$.

To account for overhead, \textsc{RH-Spec} defines a relative cost proxy
\begin{equation}
\kappa(b)
=
\mathbb{I}[b>0]\max\left\{1,\frac{b}{b_0}\right\},
\ b\in\mathcal{S}_B, b_0>0.
\label{eq:branch-cost}
\end{equation}
where $b_0$ is a reference branch size. Empty branch requests incur no cost, non-empty requests incur a fixed base cost, and branch sizes exceeding $b_0$ receive a proportional penalty.

Using this cost proxy, we define the cost-aware reward for the selected arm as $r_t^{b_t}
=
\rho_t
-
\lambda_B\kappa(b_t),$ where $\lambda_B\geq0$ controls the trade-off between rescue coverage and branch cost.
This reward favors branch sizes that rescue primary path mismatches while penalizing alternatives whose generation cost is not offset by their rescue benefit.
Let $\mu_b$ denote the expected cost-aware utility of arm $b$.
The best fixed branch-size arm is defined as
\begin{equation}
b^\star
=
\operatorname*{arg\,max}_{b\in\mathcal{S}_B}
\mu_b.
\label{eq:optimal-branch}
\end{equation}
\textsc{RH-Spec} estimates each arm online using its empirical mean
reward $\bar r_b$. While any arm has $N_b=0$, the controller selects an arm with no observed reward. \textsc{RH-Spec} then
selects the branch size by maximizing the following upper
confidence bound (UCB) index~\citep{auer2002finite}:
\begin{equation}
b_t
=
\operatorname*{arg\,max}_{b\in\mathcal{S}_B}
\left[
\bar r_b
+
\beta
\sqrt{
\frac{\log(N_{\mathrm{tot}}+1)}{N_b}
}
\right],
\label{eq:branch-ucb}
\end{equation}
where $N_b$ is the number of observed rewards for arm $b$, and
$N_{\mathrm{tot}}=\sum_{b\in\mathcal{S}_B}N_b$ denotes the total number of observed rewards.
The controller estimates each budget's utility from positions with observed verifier feedback. $\beta>0$ controls the degree of exploration, and the confidence term favors the arms with fewer resolved observations.

Once the outcome associated with $b_t$ is observed, \textsc{RH-Spec} updates
only the selected branch-size arm:
\begin{equation}
N_{b_t}
 \leftarrow
N_{b_t}+1,
\bar r_{b_t}
\leftarrow
\bar r_{b_t}
+
\frac{
r_t^{b_t}-\bar r_{b_t}
}{
N_{b_t}
}.
\label{eq:branch-update}
\end{equation}
Proposition~2 in the Appendix compares the expected utilities of two branch budgets.

\begin{algorithm}[t]
\caption{\textsc{RH-Spec} speculative scheduling}
\label{alg:kvf}
\begin{algorithmic}[1]
\REQUIRE Drafter $\mathcal{D}$, verifier $\mathcal{V}$,
initial context $c_1$
\STATE Initialize $\tau\leftarrow\emptyset$ and the two controllers
\WHILE{the task is not finished}
    \STATE Obtain $\phi_t=(w_t,\mathbf{b}_t)$; retain valid
    candidates and asynchronously refill missing candidates
    \STATE In parallel, obtain $a_t\sim\mathcal{V}(\cdot\mid c_t)$ via early or on-demand verification and compute $y_t,\rho_t$
    \IF{$y_t=1$ and the primary entry is reusable}
        \STATE $o_t\leftarrow\hat o_t$ and adopt the cached successor state
        \STATE Commit $(a_t,o_t)$ and retain the primary path
    \ELSIF{$\rho_t=1$}
        \STATE $j^\star\leftarrow
        \min\{j:\tilde a_t^{(j)}=a_t\}$
        \STATE Reuse cached isolated observation of $\tilde a_t^{(j^\star)}$ as $o_t$ and adopt its cached successor state
        \STATE Commit $(a_t,o_t)$; switch the primary path to $\mathcal{B}_t^{(j^\star)}$
    \ELSE
        \STATE Execute $a_t$ to obtain $o_t$
        \STATE Commit $(a_t,o_t)$ and discard all prepared candidates
    \ENDIF
    \STATE Update $\tau$, $c_{t+1}$, and the controllers
\ENDWHILE
\STATE \textbf{return} $\tau$
\end{algorithmic}
\end{algorithm}

\begin{table*}[!t]
\centering
\small
\setlength{\tabcolsep}{2.2pt}
\begin{tabular}{@{}lcccccccccc@{}}
\toprule
& \multicolumn{5}{c}{\textbf{ReAct (Normalized Latency $\downarrow$)}}
& \multicolumn{5}{c}{\textbf{CoT-MAD (Normalized Latency $\downarrow$)}} \\
\cmidrule(lr){2-6}\cmidrule(lr){7-11}
\textbf{Method}
& \textbf{OpenAGI} & \textbf{TravelPlanner} & \textbf{ALFWorld} & \textbf{WebShop} & \textbf{Average}
& \textbf{OpenAGI} & \textbf{TravelPlanner} & \textbf{ALFWorld} & \textbf{WebShop} & \textbf{Average} \\
\midrule
\multicolumn{11}{c}{\textbf{\textit{DeepSeek-V4-Flash}}} \\
\textsc{Serial}           & 1.423 & 1.166 & 1.197 & 1.104 & 1.223 & 1.507 & 1.231 & 1.285 & 1.098 & 1.280 \\
\textsc{Sp}$(k=2)$        & 1.000 & 1.000 & 1.000 & 1.000 & 1.000 & 1.000 & 1.000 & 1.000 & 1.000 & 1.000 \\
\textsc{Sp}$(k=4)$        & 0.761 & 0.945 & 0.935 & 0.959 & 0.900 & 0.709 & 0.914 & 0.886 & 0.970 & 0.870 \\
\textsc{Sp}$(k=6)$        & \underline{0.725} & \underline{0.933} & \underline{0.930} & \underline{0.953} & \underline{0.885}
                          & \underline{0.664} & \underline{0.907} & \underline{0.873} & \underline{0.962} & \underline{0.852} \\
\textsc{Dsp}$(\tau=0.99)$ & 0.735 & 0.941 & 0.965 & 0.990 & 0.908 & 0.686 & 0.916 & 0.946 & 0.990 & 0.885 \\
\rowcolor{RHSpecBlue}
\textbf{\textsc{RH-Spec}} & \textbf{0.572} & \textbf{0.825} & \textbf{0.671} & \textbf{0.633} & \textbf{0.675}
                          & \textbf{0.513} & \textbf{0.849} & \textbf{0.588} & \textbf{0.690} & \textbf{0.660} \\
\midrule
\multicolumn{11}{c}{\textbf{\textit{Qwen3.5-Flash}}} \\
\textsc{Serial}           & 1.237 & 1.073 & 1.220 & 1.108 & 1.160 & 1.250 & 1.040 & 1.294 & 1.148 & 1.183 \\
\textsc{Sp}$(k=2)$        & 1.000 & 1.000 & 1.000 & 1.000 & 1.000 & 1.000 & 1.000 & 1.000 & 1.000 & 1.000 \\
\textsc{Sp}$(k=4)$        & 0.917 & 0.876 & 0.863 & 0.955 & 0.903 & 0.893 & 0.979 & 0.840 & 0.927 & 0.910 \\
\textsc{Sp}$(k=6)$        & \underline{0.910} & \underline{0.844} & \underline{0.831} & \underline{0.949} & \underline{0.884}
                          & \underline{0.879} & \underline{0.974} & \underline{0.791} & \underline{0.912} & \underline{0.889} \\
\textsc{Dsp}$(\tau=0.99)$ & 0.926 & 0.865 & 0.871 & 0.972 & 0.909 & 0.898 & 0.978 & 0.858 & 0.954 & 0.922 \\
\rowcolor{RHSpecBlue}
\textbf{\textsc{RH-Spec}} & \textbf{0.814} & \textbf{0.827} & \textbf{0.773} & \textbf{0.926} & \textbf{0.835}
                          & \textbf{0.658} & \textbf{0.955} & \textbf{0.720} & \textbf{0.888} & \textbf{0.805} \\
\bottomrule
\end{tabular}
\caption{Normalized latency across benchmarks, agent settings, and model configurations (normalized to \textsc{Sp}$(k=2)$). Best results are in \textbf{bold} and second-best are \underline{underlined}. Lower is better.}
\label{tab:main-results}
\end{table*}

\section{Experiments}
\subsection{Experimental Setup}
\paragraph{Benchmarks.} We evaluate \textsc{RH-Spec} on four agent benchmarks.
OpenAGI~\citep{ge2024openagi} evaluates tool-augmented reasoning, where an agent selects and invokes tools across reasoning and execution steps. TravelPlanner~\citep{xie2024travelplanner} focuses on constrained travel planning over dates, budget, transportation, accommodation, and user preferences. ALFWorld~\citep{shridhar2021alfworld} places an agent in a text-based household environment, where it observes states and executes actions such as finding, moving, and using objects. WebShop~\citep{yao2022webshop} tests web-based shopping agents that search an online store, inspect products, and select an item satisfying a user request.

\paragraph{Agent frameworks.} For each benchmark, we evaluate two agent settings.
ReAct~\citep{yao2023react} uses a single agent that alternates
between reasoning, action selection, and environment observation.
CoT-MAD~\citep{wei2022chain,du2023improving} combines chain of thought reasoning with deliberation
among multiple agents to determine each verified action.
For each benchmark--agent setting, we evaluate 50 tasks.

\paragraph{Baselines.}
We compare \textsc{RH-Spec} with three baselines.
\textsc{Serial} performs standard sequential execution, where
the verifier generates and executes one action at each step.
\textsc{Sp}$(k)$ is the traditional round-based speculative planning with
a fixed horizon of $k$ actions, and we evaluate
$k\in\{2,4,6\}$.
\textsc{Dsp}~\citep{guan2025dynamic} uses a DistilBERT predictor to select the speculation horizon online. We set its expectile parameter to $\tau=0.99$ in the main experiments to favor lower latency.

\paragraph{Model configurations.}
We evaluate DeepSeek-V4-Flash and Qwen3.5-Flash.
The drafter and verifier use the same model: the drafter directly generates actions with thinking disabled, while the verifier follows ReAct or CoT-MAD. All methods share a single model API endpoint per benchmark, so end-to-end latency includes API queuing, tool execution, and state restoration. When a mismatch invalidates pending speculation, unsent calls are blocked while in-flight calls finish and remain counted in reported costs.

\subsection{Main Results}
Table~\ref{tab:main-results} reports normalized latency across four benchmarks, two agent settings, and two model configurations, with values normalized to traditional \textsc{Sp}$(k=2)$ within each benchmark-setting-model combination.

\textbf{Lower Action Planning Latency.}
\textsc{RH-Spec} achieves the lowest normalized latency on every benchmark and the lowest average across all four evaluated configurations, with average normalized latencies of 0.675 and 0.835 under ReAct and 0.660 and 0.805 under CoT-MAD for DeepSeek-V4-Flash and Qwen3.5-Flash, respectively.
Compared with the recent \textsc{Dsp} baseline, \textsc{RH-Spec} reduces average normalized latency by 8.1--25.7\% across the four configurations, with an average reduction of 18.0\%.

\textbf{Beyond Horizon Selection.}
Larger fixed horizons improve \textsc{Sp}, but their returns quickly saturate. Increasing $k$ from 4 to 6 reduces average latency by only 1.7\%--2.3\%, whereas \textsc{RH-Spec} further reduces the latency of \textsc{Sp}$(k=6)$ by 5.5\%--23.7\%. \textsc{RH-Spec} also outperforms \textsc{Dsp}$(\tau=0.99)$ in all four configurations, lowering its average normalized latency by 8.1\%--25.7\%. Although \textsc{Dsp} selects the horizon online, it remains round-based
and prepares new candidates only after each round. These results show that the main bottleneck is not horizon selection alone, but the round-based execution structure. \textsc{RH-Spec} addresses this bottleneck by refilling the rolling window as actions are accepted and using branch-list rescue after primary path mismatches.

\textbf{Model-Dependent Acceptance Shapes the Gain.}
\textsc{RH-Spec} yields larger improvements with DeepSeek-V4-Flash than with Qwen3.5-Flash, with latency reductions relative to \textsc{Sp}$(k=6)$ reaching 23.7\% and 22.5\% under the two DeepSeek settings, compared with 5.5\% and 9.4\% under the corresponding Qwen settings.
Other speculative baselines show the same trend, suggesting that the difference mainly comes from model-dependent acceptance patterns. \textsc{RH-Spec} benefits most when accepted actions continue across round boundaries, where the rolling window removes the wait for a new draft round. When mismatches are frequent or accepted sequences are short, fewer boundary stalls can be removed,
limiting the additional gain. Even so, \textsc{RH-Spec} achieves the lowest average normalized latency under both Qwen settings.

\begin{figure}[t]
\centering
\includegraphics[width=1\columnwidth]{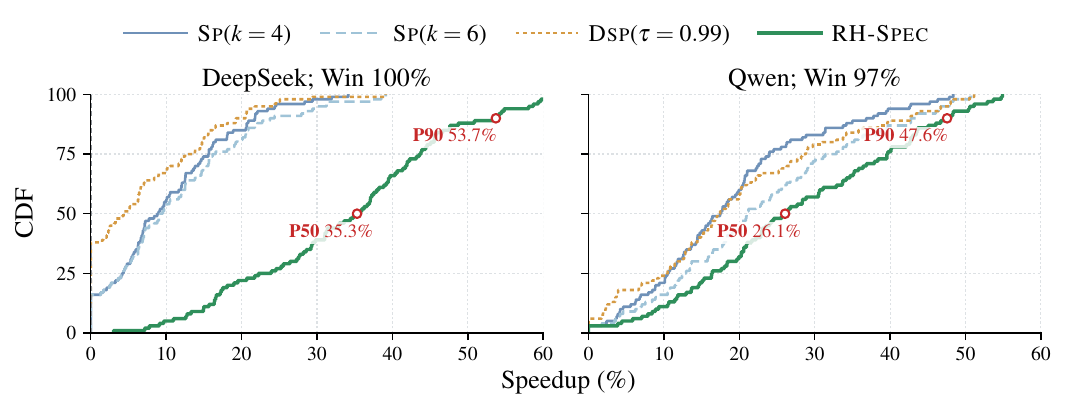}
\caption{CDF of speedup across 50 tasks of ALFWorld
relative to \textsc{Sp}$(k=2)$, averaged over ReAct and
CoT-MAD. Win denotes the fraction of task runs with positive speedup.}
\label{fig:task-cdf}
\end{figure}

\textbf{Task-Level Gains are Broad and Consistent.}
Figure~\ref{fig:task-cdf} reports the CDF of task-level speedup on 50 tasks of ALFWorld, relative to \textsc{Sp}$(k=2)$. With DeepSeek-V4-Flash, the fixed-horizon baselines show only marginal gains from $k=4$ to $k=6$, and \textsc{Dsp} offers no consistent advantage.
In contrast, \textsc{RH-Spec} achieves consistently higher task-level speedups, accelerating every task and reaching median and 90th-percentile speedups of 35.3\% and 53.7\%, respectively.
The same pattern holds with Qwen3.5-Flash, where the baseline curves remain close across most percentiles, whereas \textsc{RH-Spec} accelerates 97\% of task runs across the two settings and reaches median and 90th-percentile speedups of 26.1\% and 47.6\%, respectively. These results show  \textsc{RH-Spec} delivers broad task-level gains rather than improvements concentrated in a few outliers.

\begin{figure}[t]
\centering
\includegraphics[width=1\columnwidth]{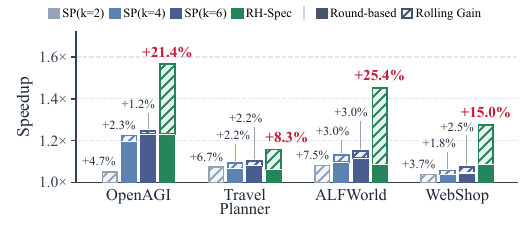}
\caption{Ablation of rolling horizon scheduling. Speedup is
measured relative to round-based \textsc{Sp}$(k=2)$ and
averaged over ReAct and CoT-MAD. Solid segments show round-based speedup, and hatching marks rolling gains.}
\label{fig:round_rolling}
\end{figure}

\begin{figure}[t]
\centering
\includegraphics[width=0.99\columnwidth]{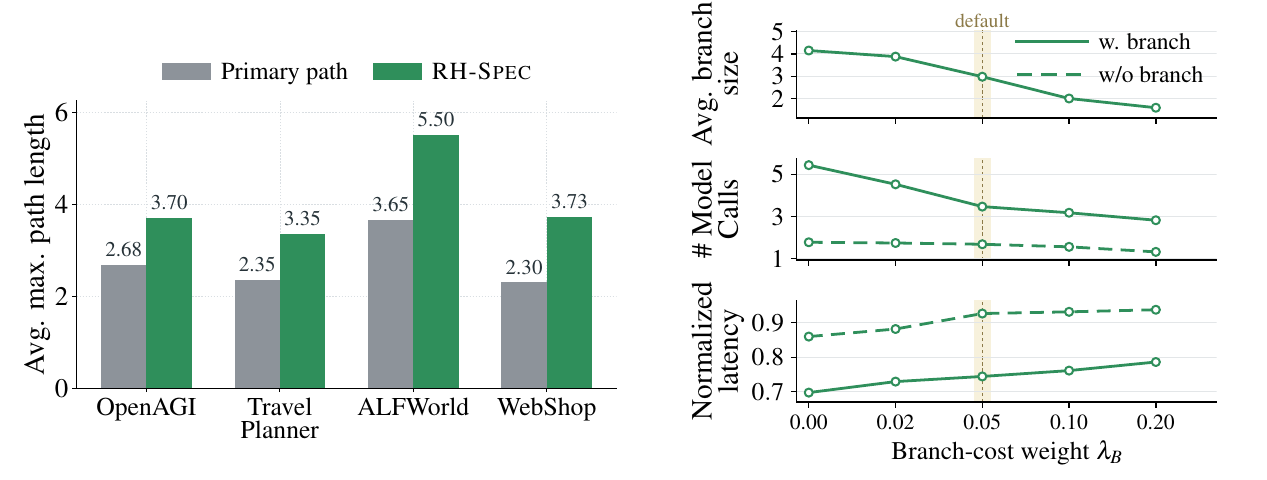}
\caption{Performance and cost of branch-list rescue, averaged
across both settings and models.}
\label{fig:branch_cost_length}
\end{figure}

\subsection{Ablation Study}
\textbf{Short Horizons Benefit More from Rolling.}
To isolate the gain from the rolling window, Figure~\ref{fig:round_rolling} compares round-based and rolling
variants of fixed-horizon \textsc{Sp} and \textsc{RH-Spec} with
branch rescue enabled. Latency is normalized to round-based
\textsc{Sp}$(k=2)$.
Rolling reduces latency at every horizon on all four benchmarks, with reductions of 3.7\%--7.5\% at $k=2$, 1.8\%--3.0\% at $k=4$, and 1.2\%--3.0\% at $k=6$.
Rolling provides larger gains at small horizons because larger $k$ already covers longer accepted sequences within each round, leaving fewer boundary waits to eliminate. Therefore, compared with dynamic-horizon \textsc{Sp}, rolling improves overlap more cost-efficiently by reducing boundary waits rather than enlarging speculative batches.

\textbf{Rescue Amplifies Rolling Gains.}
Beyond rolling alone, the full \textsc{RH-Spec} architecture delivers larger gains by combining rolling refill with branch-list rescue. Replacing the round-based variant with the rolling variant reduces
latency by 21.4\%, 8.3\%, 25.4\%, and 15.0\%, respectively,
exceeding the gains observed for the fixed-horizon \textsc{Sp}
variants. This improvement comes from joint continuation and recovery control: rolling refill removes waits after consecutive accepts, while a matched rescue branch becomes the new primary path after a mismatch and carries its prepared continuation forward without restarting from the latest verified context.

\begin{figure}[t]
\centering
\includegraphics[width=0.99\columnwidth]{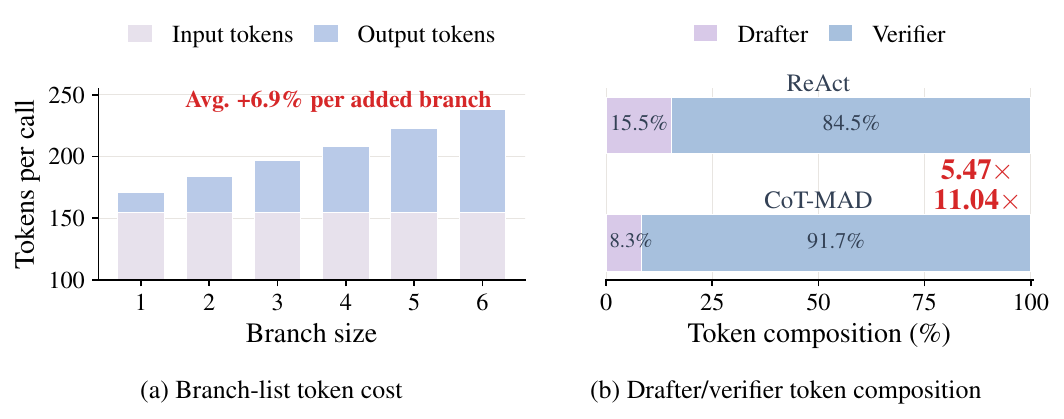}
\caption{Token cost of branch-list rescue and drafter/verifier token composition.}
\label{fig:branch_token}
\end{figure}

\textbf{Branch Rescue Turns Termination into Switching.}
Figure~\ref{fig:branch_cost_length} further examines the performance and cost of branch-list rescue. With rescue enabled, the average maximum speculative path length increases from 2.68, 2.35, 3.65, and 2.30 to 3.70, 3.35, 5.50, and 3.73 across the four benchmarks, corresponding to gains of 38.1\%, 42.6\%, 50.7\%, and 62.2\%. Without rescue, a primary path mismatch terminates the current speculative path and invalidates its remaining actions. With rescue, a matched branch replaces the mismatched primary candidate, and its prepared continuation becomes the next primary candidate. Branch-list rescue therefore turns termination into path switching, allowing accepted speculation to continue across mismatches and yielding longer accepted action sequences.

\textbf{Branch Control Preserves Latency Gains with Low Cost.}
The right panel of Figure~\ref{fig:branch_cost_length} shows how $\lambda_B$ controls the cost--latency tradeoff of branch-list rescue. As $\lambda_B$ increases from 0 to 0.20, the average branch size drops from 4.151 to 1.600 and branch-related model calls decrease from 5.433 to 2.826, while normalized latency increases from 0.697 to 0.786. Even with this cost reduction, branch-list rescue still lowers latency by 16.2\%--19.7\% compared with the corresponding no-branch setting. At the default $\lambda_B=0.05$, the controller substantially reduces branch usage with little latency loss.
To quantify the cost of branch-list rescue, Figure~\ref{fig:branch_token} profiles token usage with DeepSeek-V4-Flash. Each additional rescue branch increases the tokens per drafting call by 6.9\% on average. This overhead is modest relative to verifier processing, where the verifier consumes 5.47$\times$ and 11.04$\times$ as many tokens as the drafter under ReAct and CoT-MAD, respectively. Thus, larger branch lists can improve rescue coverage with a small increase in overall token cost.

\section{Conclusion}
We present \textsc{RH-Spec}, a rolling-horizon scheduler for lossless action speculation to accelerate LLM agents.
\textsc{RH-Spec} maintains a rolling speculation window that advances and refills after accepted actions, and uses branch-list rescue to retain a prepared continuation after a primary path mismatch.
Our evaluation shows that \textsc{RH-Spec} achieves the lowest average normalized latency, suggesting that round-based execution remains a bottleneck even with adaptive horizons. Ablations show that rolling refill eliminates boundary waits across horizons. Gains are larger with branch-list rescue, which enables path switching after mismatches.
Future work can extend this approach to heterogeneous tool costs and multi-agent workflows, where candidate utility and recovery opportunities vary across tools and roles.

\section*{Acknowledgments}
This work was supported by the National Natural Science Foundation of China (Grant Nos. 62272069, 62572084, and 62672067), the Natural Science Foundation of Chongqing (Grant No. CSTB2025TIAD-STX0033), the National Science and Technology Major Project (Project No. 2025ZD160400), and the Fundamental and Interdisciplinary Disciplines Breakthrough Plan of the Ministry of Education of China (Project No. JYB2025XDXM901).

The authors used generative AI tools to assist
with language polishing.

\bibliography{aaai2027}

\clearpage
\appendix
\setcounter{secnumdepth}{2}

\twocolumn[
    \begin{center}
        {\LARGE\bfseries Appendix for Keep Feeding: Accelerating AI Agents via Rolling-horizon Action Speculation}
    \end{center}
    \vspace{0.3cm}
]

\section{Execution Isolation and Losslessness Analysis}
\label{app:lossless-analysis}

Speculating actions in stateful environments requires isolating
uncommitted state transitions so that rejected primary or rescue
branches cannot affect the committed environment state. We
formalize the execution assumptions underlying \textsc{RH-Spec}
and prove its conditional trajectory-level losslessness.

\begin{assumption}[Isolated Execution, Gating, and Transition Fidelity]
\label{assump:isolation}
Let $s_t$ denote the committed environment state at step $t$, and
let $(s_{t+1}, o_t) = \mathcal{T}(s_t, a_t)$ denote the
environment transition produced by executing action $a_t$ from
$s_t$. We assume:
\begin{enumerate}
    \item \emph{Snapshot isolation:} Every speculative action
    (primary or rescue) executes on an isolated snapshot of its
    parent state along the active speculative path without
    mutating the committed state or interfering with sibling
    branches; discarding any rejected branch leaves the committed
    state unchanged.
    \item \emph{Irreversible-action gating:} Actions with
    irreversible external side effects are excluded from
    speculative execution and deferred until verified by
    $\mathcal{V}$. An action that depends on a
    deferred observation waits until that observation is available.
    \item \emph{Deterministic transition fidelity:} For
    each action covered by the proposition, the serial successor state
    and observation are determined by the parent state and action.
    For an action eligible for speculation, executing it on an isolated
    snapshot of that parent state yields the same pair
    $\displaystyle \mathcal{T}(s,a)$.
\end{enumerate}
\end{assumption}

Let $\tilde{\tau} = \{(s_t, c_t, a_t, s_{t+1}, o_t)\}_{t=1}^{n}$
denote the state-augmented trajectory, whose projection onto
$\{(c_t, a_t, o_t)\}_{t=1}^{n}$ is the trajectory $\tau$ in
Definition~4 of the main paper. Both executions use
the same initial state and context and the same stopping rule on the
committed history. Under serial execution with
verifier $\mathcal{V}$, deterministic transition
$\mathcal{T}(s_t, a_t) = (s_{t+1}, o_t)$, and context update
$c_{t+1} = c_t \oplus (a_t, o_t)$, the probability of a
feasible committed prefix of length $\displaystyle n$ factorizes as
\begin{equation}
\begin{aligned}
&P_{\mathrm{serial}}(\tilde{\tau}\mid s_1,c_1) \\
&= \prod_{t=1}^{n} P_{\mathcal{V}}(a_t \mid c_t) \\
&\quad \times \prod_{t=1}^{n}
  \mathbb{I}\!\left[(s_{t+1}, o_t) = \mathcal{T}(s_t, a_t)\right] \\
&\quad \times \prod_{t=1}^{n-1}
  \mathbb{I}\!\left[c_{t+1} = c_t \oplus (a_t, o_t)\right].
\end{aligned}
\label{eq:app-serial-factor}
\end{equation}

\begin{proposition}[Conditional Trajectory-Level Losslessness]
\label{prop:lossless}
Under Assumption~\ref{assump:isolation} and the verifier
sampling condition stated below, \textsc{RH-Spec}
(Algorithm~1) preserves the committed trajectory distribution of
serial execution under verifier $\mathcal{V}$, i.e.,
$\displaystyle \tau_{\textsc{RH-Spec}}\overset{d}{=}\tau$. Moreover, under coupled
verifier sampling (identical verifier outputs given identical
contexts $c_t$), \textsc{RH-Spec} produces the exact same
committed trajectory: $\tau_{\textsc{RH-Spec}} = \tau$.
\end{proposition}

\begin{proof}
We prove by induction on step $t \in \{1, \ldots, n\}$ that at
the start of step $t$:
(i) the committed prefix $(s_1, c_1, \ldots, s_t, c_t)$ has the
same distribution as under serial execution; and
(ii) \emph{(buffer parent invariant)} when a cached
primary or rescue transition reaches the front of the window and is
reused at step $\displaystyle t$, its original parent state and context
agree with the committed pair $\displaystyle (s_t,c_t)$.

\paragraph{Base case ($t=1$).}
Both \textsc{RH-Spec} and serial execution start from the same
initial state and context $(s_1, c_1)$, and all initial
candidates prepared for slot $1$ branch directly from
$(s_1, c_1)$. Hence (i) and (ii) hold at $t=1$.

\paragraph{Inductive step.}
Assume (i) and (ii) hold at step $t$. Let
$\displaystyle H_t$ denote the committed history at the start of the step.
Conditional on $\displaystyle H_t$, the verifier action used for commitment
has distribution $\displaystyle P_{\mathcal V}(\cdot\mid c_t)$.
For early verification, one sufficient rule is to reserve one fresh draw
for each tentative prefix and use it when that exact prefix is realized,
provided that reaching the prefix is independent of the draw's value
conditional on its input.
We examine the three runtime cases of Algorithm~1.
A cache hit requires an executed transition for the
matching parent and the complete verified action, including its arguments.
Deferred actions follow Case~3.

\begin{itemize}
    \item \textbf{Case 1 (Primary match, $y_t=1$).}
    Here $\hat a_t = a_t$. By invariant (ii) and
    Assumption~\ref{assump:isolation}(1),(3), $\hat a_t$ was
    executed on an isolated snapshot of $s_t$, yielding
    $(\hat s_{t+1}, \hat o_t) = \mathcal{T}(s_t, a_t)$.
    Committing $(a_t, \hat s_{t+1}, \hat o_t)$ sets
    $(s_{t+1}, o_t) = \mathcal{T}(s_t, a_t)$ and
    $c_{t+1} = c_t \oplus (a_t, o_t)$. All off-path rescue
    snapshots at step $t$ are discarded without affecting
    $s_{t+1}$. Any retained candidates previously prepared for
    slot $t+1$ along the primary path were conditioned on
    $c_t \oplus (\hat a_t, \hat o_t) = c_{t+1}$ and,
    when eligible for speculative execution, were
    executed on isolated snapshots of $\hat s_{t+1} = s_{t+1}$; newly
    refilled candidates also branch from $(s_{t+1}, c_{t+1})$.
    Thus (i) and (ii) hold at $t+1$.

    \item \textbf{Case 2 (Rescue match, $y_t=0, \rho_t=1$).}
    Here $\tilde a_t^{(j^\star)} = a_t$. By invariant (ii) and
    Assumption~\ref{assump:isolation}(1),(3),
    $\tilde a_t^{(j^\star)}$ was executed on an isolated snapshot
    of $s_t$, yielding the real transition
    $(\tilde s_{t+1}^{(j^\star)}, \tilde o_t^{(j^\star)}) =
    \mathcal{T}(s_t, a_t)$. Committing this transition sets
    $(s_{t+1}, o_t) = \mathcal{T}(s_t, a_t)$ and
    $c_{t+1} = c_t \oplus (a_t, o_t)$. All other speculative structures are discarded
without altering $s_{t+1}$. The promoted one-step
    continuation $\tilde a_{t+1}^{(j^\star)\prime}$ was generated
    from the real branch context
    $c_t \oplus (\tilde a_t^{(j^\star)}, \tilde o_t^{(j^\star)})
    = c_{t+1}$ and, when eligible for speculative execution,
    was pre-executed on an isolated snapshot of
    $\tilde s_{t+1}^{(j^\star)} = s_{t+1}$; it enters slot $t+1$
    as the speculative primary candidate and is not committed
    until verified by $\mathcal{V}(\cdot \mid c_{t+1})$. Any
    newly refilled candidates for slot $t+1$ likewise branch from
    $(s_{t+1}, c_{t+1})$. Thus (i) and (ii) hold at $t+1$.

    \item \textbf{Case 3 (No match or gated action).}
    All prepared speculative branches are discarded, leaving
    $s_t$ unchanged by
    Assumption~\ref{assump:isolation}(1)--(2). \textsc{RH-Spec}
    directly executes $a_t$ once on $s_t$ to obtain
    $(s_{t+1}, o_t) = \mathcal{T}(s_t, a_t)$ and updates
    $c_{t+1} = c_t \oplus (a_t, o_t)$. Subsequent speculative
    candidates for slot $t+1$ are prepared afresh from
    $(s_{t+1}, c_{t+1})$. Thus (i) and (ii) hold at $t+1$.
\end{itemize}

By induction and Eq.~\eqref{eq:app-serial-factor},
$\displaystyle \tilde{\tau}_{\textsc{RH-Spec}}\overset{d}{=}\tilde{\tau}$, and
projecting onto $\{(c_t, a_t, o_t)\}_{t=1}^{n}$ yields
$\displaystyle \tau_{\textsc{RH-Spec}}\overset{d}{=}\tau$. Under coupled verifier
sampling (identical $a_t$ given identical $c_t$ at each step),
the same induction yields step-wise equality
$(c_t, a_t, o_t)_{\textsc{RH-Spec}} =
(c_t, a_t, o_t)_{\mathrm{serial}}$ for all $t$, establishing
$\tau_{\textsc{RH-Spec}} = \tau$.
\end{proof}

\begin{remark}[Scope and Benchmark Isolation Instantiation]
\label{rem:isolation}
Proposition~\ref{prop:lossless} characterizes
\emph{trajectory-level losslessness} under isolated execution,
which is distinct from eliminating side effects in unisolated
external systems (handled by irreversible-action gating in
Assumption~\ref{assump:isolation}). Across the evaluated
benchmarks, branch isolation is instantiated via TextWorld
reset/prefix replay in ALFWorld, session/page state cloning in
WebShop, and deep-copied branch state in TravelPlanner, while
OpenAGI is planning-only; speculative observations are cached
per parent-state/action pair and reused only upon verifier match.
Proposition~\ref{prop:lossless} covers stochastic verifier
sampling. Stochastic tool outputs, such as those of \texttt{Planner} in
TravelPlanner, fall outside its deterministic-transition assumption.
Snapshot isolation still protects the committed state when a branch
is discarded.
\end{remark}

\section{Controller Analysis}
\label{app:controller-analysis}

This section analyzes two properties of the online controllers.
First, we characterize how the window controller responds to
consecutive primary matches and mismatches. Second, we analyze
the marginal utility of branch size under an objective that
balances rescue coverage against branch cost.

\subsection{Window Size Control}
\label{app:window-analysis}

\textsc{RH-Spec} maintains an exponentially weighted moving
average $m_t\in[0,1]$ over the primary path outcomes available
before step $t$:
\begin{equation}
\begin{aligned}
m_t
={}&
\alpha y_{t-1}
+\alpha(1-\alpha)y_{t-2}
+\cdots \\
&+
\alpha(1-\alpha)^{t-2}y_1
+
(1-\alpha)^{t-1}m_1,
\end{aligned}
\label{eq:app-window-ewma}
\end{equation}
where $m_1\in[0,1]$ is the initial value and
$\alpha\in(0,1]$ controls the weight assigned to recent outcomes.
The primary path outcome observed at step $t-1$ is
\begin{equation}
y_{t-1}
=
\mathbb{I}
\left[
\hat a_{t-1}=a_{t-1}
\right]
\in\{0,1\}.
\label{eq:app-primary-outcome}
\end{equation}
Here $\displaystyle \hat a_{t-1}$ denotes the original
primary candidate before any rescue promotion. The lemma counts
consecutive resolved primary outcomes in committed order.
At the beginning of step $t$, the window size is selected as
\begin{equation}
w_t
=
\phi_W(m_t),
\qquad
w_t\in\mathcal{W},
\label{eq:app-window-control}
\end{equation}
where $\mathcal{W}$ is the set of admissible window sizes and
$\phi_W$ is nondecreasing.

\begin{lemma}[Response to consecutive outcomes]
\label{lem:window-response}
Let $q\geq1$ be an integer. After $q$ consecutive primary
matches,
\begin{equation}
m_{t+q}
=
1-(1-\alpha)^q(1-m_t).
\label{eq:consecutive-matches}
\end{equation}
After $q$ consecutive primary path mismatches,
\begin{equation}
m_{t+q}
=
(1-\alpha)^q m_t.
\label{eq:consecutive-mismatches}
\end{equation}
Consequently, consecutive primary matches cannot decrease the
selected window size, while consecutive primary path mismatches
cannot increase it.
\end{lemma}

\begin{proof}
Equation~\eqref{eq:app-window-ewma} is equivalent to the recursive
update
\begin{equation}
m_{s+1}
=
(1-\alpha)m_s+\alpha y_s.
\label{eq:app-window-recursive}
\end{equation}
For $q$ consecutive primary matches, $y_s=1$ for
$s=t,\ldots,t+q-1$. Repeated substitution into
Eq.~\eqref{eq:app-window-recursive} gives
Eq.~\eqref{eq:consecutive-matches}. For $q$ consecutive
primary path mismatches, $y_s=0$ over the same range, giving
Eq.~\eqref{eq:consecutive-mismatches}.

Since $m_t\in[0,1]$ and $\alpha\in(0,1]$,
Eq.~\eqref{eq:consecutive-matches} is no smaller than $m_t$,
whereas Eq.~\eqref{eq:consecutive-mismatches} is no larger than
$m_t$. The corresponding result for the selected window size
follows from the monotonicity of $\phi_W$.
\end{proof}

\subsection{Branch Size Utility}
\label{app:branch-analysis}

For the requested branch budget $b_t\in\mathcal{S}_B$,
let $\displaystyle \mathcal B_t$ denote the rescue branches
available for reuse after filtering, with
$\displaystyle |\mathcal B_t|\le b_t$. The rescue outcome is defined as
\begin{equation}
\rho_t
=
\mathbb{I}\!\left[
\hat a_t\neq a_t
\;\land\;
\exists j\in\{1,\ldots,|\mathcal B_t|\}:
\tilde a_t^{(j)}=a_t
\right].
\label{eq:app-rescue-outcome}
\end{equation}
Thus, $\rho_t=1$ when the primary candidate mismatches the
verified action and the selected rescue list contains a matching
candidate; otherwise, $\rho_t=0$.

The branch cost proxy is
\begin{equation}
\kappa(b)
=
\mathbb{I}[b>0]
\max\left\{
1,\frac{b}{b_0}
\right\},
\qquad
b\in\mathcal{S}_B,
\quad
b_0>0,
\label{eq:app-branch-cost}
\end{equation}
where $b_0$ is a reference branch size. Empty branch requests
incur no cost, nonempty requests incur a base cost, and branch
sizes exceeding $b_0$ receive a proportional penalty.

The reward assigned to the selected arm is
\begin{equation}
r_t^{b_t}
=
\rho_t
-
\lambda_B\kappa(b_t),
\label{eq:app-branch-reward}
\end{equation}
where $\lambda_B\geq0$ controls the trade-off between rescue
coverage and branch cost.

Consider positions with observed verifier feedback.
For each branch size $b\in\mathcal{S}_B$ selected with
positive probability among these positions, let
\begin{equation}
p_b
=
\mathbb{E}
\left[
\rho_t
\mid
b_t=b
\right]
\label{eq:expected-rescue-coverage}
\end{equation}
denote the probability of a primary mismatch and a
rescue match among verified positions assigned budget $\displaystyle b$.
The corresponding expected utility is
\begin{equation}
\begin{aligned}
\mu_b
&=
\mathbb{E}
\left[
r_t^{b_t}
\mid
b_t=b
\right] \\
&=
p_b-\lambda_B\kappa(b).
\end{aligned}
\label{eq:expected-branch-utility}
\end{equation}

\begin{proposition}[Marginal utility of branch size]
\label{prop:branch-tradeoff}
For any two such branch sizes $b_1,b_2\in\mathcal{S}_B$ with
$b_1<b_2$, their expected utilities satisfy
\begin{equation}
\mu_{b_2}-\mu_{b_1}
=
\left(
p_{b_2}-p_{b_1}
\right)
-
\lambda_B
\left[
\kappa(b_2)-\kappa(b_1)
\right].
\label{eq:branch-marginal-utility}
\end{equation}
Consequently, $b_2$ has no lower expected utility than $b_1$
if and only if
\begin{equation}
p_{b_2}-p_{b_1}
\geq
\lambda_B
\left[
\kappa(b_2)-\kappa(b_1)
\right].
\label{eq:branch-utility-condition}
\end{equation}
\end{proposition}

\begin{proof}
Applying Eq.~\eqref{eq:expected-branch-utility} to $b_1$ and
$b_2$ and taking the difference gives
Eq.~\eqref{eq:branch-marginal-utility}. Rearranging
$\mu_{b_2}\geq\mu_{b_1}$ gives
Eq.~\eqref{eq:branch-utility-condition}.
\end{proof}

Proposition~\ref{prop:branch-tradeoff} compares the
expected utilities of two branch budgets. This result does not require
rescue coverage to increase monotonically
with branch size. The UCB controller estimates $\mu_b$ from
observed rewards and balances exploration across branch sizes
with exploitation of arms having higher estimated utility.

\section{Branch Candidate Generation}
\label{app:branch-generation}

At each prepared lookahead position $t$, the drafter
$\mathcal{D}$ generates up to $b_t$ rescue candidates conditioned
on the context $c_t$ associated with that position and the primary
candidate $\hat a_t$. All rescue candidates at that position are
generated from the same parent context as $\hat a_t$. The
generated candidates are parsed according to the corresponding
benchmark action schema and filtered to remove invalid or
duplicate actions.

For each valid rescue candidate $\tilde a_t^{(j)}$ eligible
for speculative execution,
\textsc{RH-Spec} executes the candidate in parallel on an
isolated snapshot of the same parent state $s_t$ to obtain its
real successor state and observation
$(\tilde s_{t+1}^{(j)}, \tilde o_t^{(j)})$. The drafter then
generates one additional action conditioned on the resulting
real branch context
$c_t \oplus (\tilde a_t^{(j)}, \tilde o_t^{(j)})$
and stores it as the one-step continuation
$\displaystyle \tilde a_{t+1}^{(j)\prime}$. If eligible for speculative
execution, this continuation is pre-executed on an isolated snapshot of
$\displaystyle \tilde s_{t+1}^{(j)}$. The rescue candidate and its
continuation form the rescue branch
\begin{equation}
\mathcal{B}_t^{(j)}
=
\left(
\tilde a_t^{(j)},
\tilde a_{t+1}^{(j)\prime}
\right),
\qquad
j=1,\ldots,|\mathcal B_t|.
\label{eq:app-rescue-branch}
\end{equation}
Neither the rescue candidate nor its promoted continuation is
committed before verification by $\mathcal{V}$, and rejected
branches together with their isolated state copies are discarded
without affecting the committed state.

Table~\ref{tab:branch_prompt} presents the prompt used to generate
rescue candidates. Table~\ref{tab:action_formats} summarizes the
action schemas used for the evaluated benchmarks.

\begin{table}[t]
\centering
\caption{Prompt used for rescue candidate generation. A single
drafter call returns up to $b_t$ alternative actions.}
\label{tab:branch_prompt}
\scriptsize
\begingroup
\setlength{\fboxsep}{6pt}
\setlength{\fboxrule}{0.6pt}
\fcolorbox{RH-SpecPromptBorder}{RH-SpecPromptBlue}{%
\begin{minipage}{0.89\columnwidth}
\ttfamily\raggedright
You are generating rescue candidates that may match the
verifier action for [benchmark].\\
Task: [task].\\
Current observation: [observation].\\
Verified prefix: [committed actions].\\
Primary draft for this step: [primary action].\\
Valid action format: [benchmark action schema].\\
Return ONLY a JSON array of up to $b_t$ alternative action
strings.\\
Do not repeat the primary action.\\
Do not explain.
\end{minipage}}
\endgroup
\end{table}

\begin{table}[t]
\centering
\caption{Action schemas used to instantiate the action-format
field in Table~\ref{tab:branch_prompt}.}
\label{tab:action_formats}
\scriptsize
\begingroup
\setlength{\fboxsep}{6pt}
\setlength{\fboxrule}{0.6pt}
\fcolorbox{RH-SpecPromptBorder}{RH-SpecPromptBlue}{%
\begin{minipage}{0.89\columnwidth}
\raggedright
\textbf{OpenAGI:}
\texttt{\textless tool\textgreater Tool\textless/tool\textgreater},
where \texttt{Tool} is an OpenAGI tool or
\texttt{TERMINATE}.\\[2pt]

\textbf{TravelPlanner:}
\texttt{Tool[args]}, with tools including
\texttt{FlightSearch},
\texttt{GoogleDistanceMatrix},
\texttt{CitySearch},
\texttt{AccommodationSearch},
\texttt{RestaurantSearch},
\texttt{AttractionSearch},
\texttt{NotebookWrite}, and
\texttt{Planner}.\\[2pt]

\textbf{ALFWorld:}
one admissible text-game command, such as
\texttt{go to},
\texttt{open},
\texttt{take},
\texttt{put},
\texttt{heat},
\texttt{clean}, or
\texttt{examine}.\\[2pt]

\textbf{WebShop:}
\texttt{search[query]} or
\texttt{click[visible item/button]}.
\end{minipage}}
\endgroup
\end{table}

\end{document}